\documentclass[letterpaper]{article}

\usepackage{aaai2027}
\usepackage[hyphens]{url}
\usepackage{graphicx}
\usepackage{natbib}
\usepackage{caption}
\usepackage{booktabs}
\usepackage{multirow}
\usepackage{algorithm}
\usepackage{algpseudocode}
\usepackage{amsmath}
\usepackage{amssymb}
\usepackage{array}
\usepackage{bm}

\graphicspath{{picture/}}

\newcolumntype{L}[1]{>{\raggedright\arraybackslash}p{#1}}
\newcolumntype{C}[1]{>{\centering\arraybackslash}p{#1}}

\newcommand{\method}{EAAR}
\newcommand{\oursquality}{\method{}$_{\mathrm{quality}}$}
\newcommand{\oursfast}{\method{}$_{\mathrm{fast}}$}
\newcommand{\stepcomp}{Step Compression}
\newcommand{\nfe}{NFE}

\title{\method{}: Reliability-Controlled Verification for Visual Autoregressive Speculative Decoding}
\author{
    Zhenbang Ren\textsuperscript{\rm 1},
    Jingyu Li\textsuperscript{\rm 2}\corresponding,
    Juntao Liang\textsuperscript{\rm 1},
    Yang Zheng\textsuperscript{\rm 3},\\
    Hengrui Hu\textsuperscript{\rm 1},
    Lili Chen\textsuperscript{\rm 4},
    Mingwei Zhou\textsuperscript{\rm 4},
    Lan Zhang\textsuperscript{\rm 1}\corresponding
}
\affiliations{
    \textsuperscript{\rm 1}University of Science and Technology of China\\
    \textsuperscript{\rm 2}Institute of Artificial Intelligence, Hefei Comprehensive National Science Center, Hefei, China\\
    \textsuperscript{\rm 3}University of Electronic Science and Technology of China\\
    \textsuperscript{\rm 4}Dahua Technology Co., Ltd\\
    xiaoenren72@gmail.com
}

\begin{document}
\maketitle

\begin{abstract}

Visual autoregressive image generation requires hundreds or thousands of sequential target-model decisions. Although speculative decoding reduces target-side work through draft-then-verify generation, exact verification can often reject plausible visual-token continuations. Conversely, while relaxed verification improves throughput, unsupported inexact acceptance can degrade image fidelity. To address this dilemma, we introduce EAAR, a training-free verifier-side policy whose core reliability mechanism is an entropy-scheduled hard local-support gate. For each verified candidate, target entropy determines the admissible target-embedding neighborhood and its required probability mass; the core gate commits an inexact candidate only when both support conditions are satisfied. For throughput-oriented settings, an optional neighborhood-constrained relaxed-boundary branch probabilistically reconsiders selected hard-gate rejections. Across standard benchmarks including COCO and PartiPrompts, \method{} achieves step compression ranging from \(3.70\times\) to \(4.83\times\), exposing a controllable quality--throughput frontier without retraining.

\end{abstract}

\section{Introduction}
\label{sec:introduction}

Visual autoregressive generation formulates image synthesis as next-token prediction over discrete visual codes. Stronger tokenizers, larger usable codebooks, and scalable autoregressive transformers have made it competitive for image synthesis \citep{yu2023language,zhu2024scalingcodebook,sun2024llamagen,tian2024var,xiong2025gigatok,chu2026semantic}. Nevertheless, inference speed remains limited by the sequential decoding paradigm, because a complete image requires hundreds or thousands of target-model decisions.

Speculative decoding accelerates autoregressive inference through draft-then-verify generation. A lightweight draft model proposes candidate tokens, and the target model verifies them in parallel \citep{leviathan2023fast,chen2023accelerating}, with later work studying optimal-transport matching and theoretical foundations \citep{sun2023spectr,yin2024theoretical}. Recent work further studies approximate verification and visual autoregressive acceleration \citep{zhong2025speeding,so2025grouped,teng2026speculative}. Exact acceptance preserves the target model distribution and also enables lossless acceleration. However, exact token identity can be overly conservative for visual generation, because multiple discrete codes can represent plausible local continuations. Selective inexact acceptance can improve speed, but unsupported acceptance can degrade fidelity. Proposal-centric methods \citep{teng2024accelerating,so2025grouped,jang2024lantern,park2025lantern++,teng2026speculative} accelerate visual autoregressive generation by improving the supply of candidate tokens. Yet candidate supply alone does not determine which verified candidates should be committed. Once verification is relaxed beyond exact token identity, the verification stage needs an acceptance boundary that is sensitive to token-level uncertainty and that can reject candidates not locally supported by the target distribution.

\begin{figure}[t]
    \centering
    \includegraphics[width=\columnwidth]{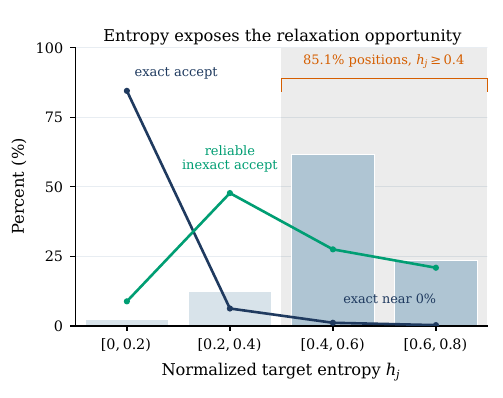}
    \caption{Motivation for \method{} as entropy-scheduled reliable acceptance. On sampled COCO verification positions, exact acceptance concentrates in low-entropy bins, while reliable inexact acceptance appears mainly after target entropy increases. The shaded region marks positions with $h_j \ge 0.4$, covering 85.1\% of verified positions and exposing the opportunity for controlled relaxed acceptance.}
    \label{fig:motivation}
\end{figure}

Figure~\ref{fig:motivation} suggests entropy as a useful signal for this boundary \citep{ma2025entropy}. On sampled COCO verification positions, exact acceptance is concentrated in low-entropy regions, whereas many verified positions lie in higher-entropy regimes where multiple visual tokens may be plausible. This creates room for controlled inexact acceptance. However, entropy alone is insufficient: accepting every uncertain candidate would ignore whether the target model assigns probability mass to the corresponding local visual-token region. Reliable relaxed verification therefore requires two coupled decisions: how much local relaxation to allow, and whether the scheduled local region has enough target-side support.

Based on this observation, we introduce \method{} (Entropy-Adaptive Acceptance Relaxation), a training-free verifier-side policy whose core is an entropy-scheduled hard local-support gate. For each verified position, \method{} uses token-wise entropy to determine the admissible target-embedding neighborhood and its required neighborhood mass, and the core gate commits an inexact candidate only when local compatibility and target-side support are both satisfied. For throughput-oriented inference, \method{} optionally enables a neighborhood-constrained relaxed-boundary branch that probabilistically reconsiders selected hard-gate rejections. Across COCO and PartiPrompts, the named quality and fast profiles span 3.70$\times$--4.83$\times$ Step Compression and 3.77$\times$--4.69$\times$ relative speed, with CLIP-Score between 32.02 and 33.12. On COCO, \oursquality{} reaches 3.70$\times$ Step Compression with CLIP-Score 33.12, while \oursfast{} reaches 4.23$\times$ relative speed and 4.28$\times$ Step Compression. We therefore present \method{} as a controllable quality--throughput frontier rather than a single universally dominant configuration. Our contributions are:


\begin{itemize}
    \item We formulate approximate visual autoregressive speculative decoding as an entropy-scheduled reliability-control problem after target verification, separating target uncertainty from candidate support.
    \item We introduce \method{}, whose core is a training-free entropy-scheduled hard local-support gate, together with an optional neighborhood-constrained relaxed-boundary extension for throughput-oriented inference.
    \item We evaluate both \method{} profiles on COCO and PartiPrompts, compare them with LANTERN++ in the same experimental environment, and report published baseline results, including GSD.
\end{itemize}

\section{Related Work}
\label{sec:related}

\paragraph{Visual autoregressive generation and tokenization.}
Discrete visual tokenizers originate from VQ-style representation learning and hierarchical or adversarial variants \citep{oord2017vqvae,razavi2019generating,esser2021taming,yu2021vector}. Systems such as DALL-E and Parti established visual-code generation as a scalable synthesis route \citep{ramesh2021zero,yu2022scaling}, while Chameleon extended token-based autoregression to mixed image--text sequences \citep{team2024chameleon}. Recent work scales codebooks, transformers, next-scale prediction, and semantic vocabularies \citep{zhu2024scalingcodebook,yu2023language,sun2024llamagen,tian2024var,liu2024lumina,xin2025lumina2,xiong2025gigatok,chu2026semantic}. \method{} targets the target-model decisions that remain under visual-token autoregression.

\paragraph{Speculative decoding and visual acceleration.}
Speculative decoding drafts future tokens and verifies them with the target model \citep{stern2018blockwise,leviathan2023fast,chen2023accelerating}. Draft--target matching and candidate construction have been improved through optimal transport, distillation, tree search or verification, multiple heads, and feature prediction \citep{sun2023spectr,zhou2023distillspec,hu2024accelerated,miao2023specinfer,cai2024medusa,li2024eagle,li2024eagle2}. Lookahead, approximate verification, and theory address complementary bottlenecks \citep{fu2024lookahead,zhong2025speeding,yin2024theoretical}. Visual accelerators use Jacobi refinement, spatial parallelism, grouped or static candidates, relaxed acceptance, denoising-assisted drafts, and continuous-space speculation \citep{teng2024accelerating,he2024zipar,wang2024parallelized,so2025grouped,jang2024lantern,park2025lantern++,teng2026speculative,teng2025sjdpp,wang2024continuous}. Multimodal speculative decoders such as DREAM and ViSpec instead accelerate language tokens conditioned on visual inputs \citep{hu2025dream,kang2025vispec}; \method{} verifies discrete image tokens and focuses on target-side support for inexact commitment.

\paragraph{Uncertainty-aware acceptance.}
Entropy-aware decoding and locally typical sampling show that distribution shape can guide generation \citep{holtzman2020curious,meister2023locally}, while visual-token analysis connects entropy to prediction difficulty \citep{ma2025entropy}. Entropy alone does not establish local compatibility. \method{} therefore uses entropy only to schedule the verifier boundary, then tests target-embedding membership and neighborhood probability mass before modulating commitment.

\section{Preliminaries}
\label{sec:preliminaries}

Let $x_{1:T}$ denote the sequence of discrete image tokens generated by a visual autoregressive model over vocabulary $\mathcal{V}$. The target model is denoted by $P_{\theta}$. Given a prefix $x_{<i}$, the target model outputs a conditional distribution over the next token,
\begin{equation}
    P_i = P_{\theta}(\cdot \mid x_{<i}) \in \Delta^{|\mathcal{V}|-1},
\end{equation}
where $\Delta^{|\mathcal{V}|-1}$ denotes the probability simplex over $\mathcal{V}$. For a token $v \in \mathcal{V}$, we write
\begin{equation}
    P_i(v) = P_{\theta}(x_i = v \mid x_{<i})
\end{equation}
for the probability assigned to $v$ at position $i$. The notation $P_i$ therefore refers to the target distribution at position $i$, while $P_i(v)$ refers to the scalar probability of token $v$ under that distribution.

Autoregressive decoding uses one target-model evaluation for each accepted token. We measure target-side work by the number of function evaluations, denoted \nfe{}, and by
\begin{equation}
    \mathrm{Step\ Compression} = \frac{T}{\nfe}.
    \label{eq:stepcomp}
\end{equation}
Lower \nfe{} and higher \stepcomp{} indicate fewer target evaluations per generated image.

Speculative decoding separates candidate proposal from target verification \citep{leviathan2023fast,chen2023accelerating}. Given prefix $x_{<i}$, a proposal mechanism drafts a length-$L$ block of candidate tokens,
\begin{equation}
    \hat{x}_{i:i+L-1}
    =
    (\hat{x}_i,\ldots,\hat{x}_{i+L-1}).
\end{equation}
The target model then verifies the proposed positions in parallel. For a candidate position $j$ with $i \leq j \leq i+L-1$, the verified target distribution is computed under the draft-conditioned prefix
\begin{equation}
    P_j = P_{\theta}(\cdot \mid x_{<i} \circ \hat{x}_{i:j-1}),
\end{equation}
where $\circ$ denotes sequence concatenation. When $j=i$, the draft-conditioned prefix reduces to $x_{<i}$. We write the acceptance policy as
\begin{equation}
    a_j = \mathcal{A}(\hat{x}_j, P_j, x_{<i} \circ \hat{x}_{i:j-1}) \in \{0,1\},
\end{equation}
where $a_j=1$ means that the drafted token $\hat{x}_j$ is committed and $a_j=0$ means that the candidate is rejected. During verification, accepted candidates form a prefix of the proposed block. At the first rejection, decoding commits a fallback token sampled or selected from the target distribution at that position, discards the remaining drafted candidates, and starts a new block.

The proposal mechanism determines candidate supply, and the acceptance policy determines which verified candidates are accepted. Exact acceptance preserves the target-model distribution \citep{leviathan2023fast,chen2023accelerating}, whereas approximate schemes admit selected inexact tokens \citep{zhong2025speeding,jang2024lantern,park2025lantern++}. \method{} focuses on the acceptance boundary after target verification, where the verified distribution $P_j$ is available and the system must decide whether an inexact draft token is reliable enough to commit.

\section{Method}
\label{sec:method}

\method{} is a training-free verifier-side acceptance policy applied after parallel target verification. \method{} does not modify the target generator, proposal model, or tokenizer. Given a verified draft token $\hat{x}_j$ and the target distribution $P_j$, \method{} accepts exact candidates directly and evaluates inexact candidates through an entropy-scheduled reliability boundary.

\begin{figure*}[t]
    \centering
    \includegraphics[width=\textwidth]{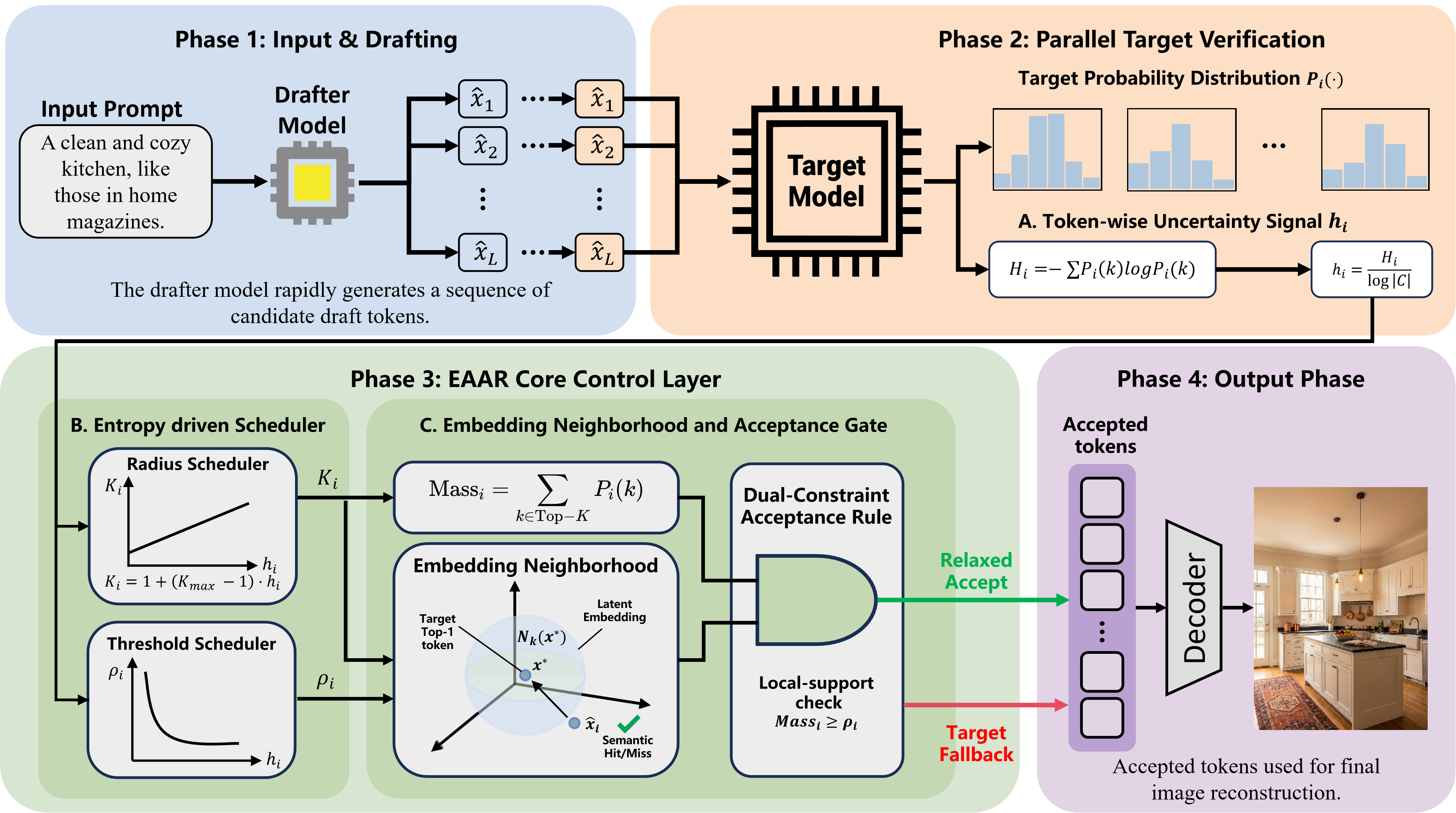}
    \caption{Overview of \method{} as entropy-scheduled reliable acceptance after target verification. A speculative backbone drafts candidate visual tokens, the target model verifies the block in parallel, and \method{} decides which verified candidates to accept. The hard local-support gate provides the dual-constraint reliability criterion; an optional neighborhood-constrained relaxed-boundary path recovers selected hard-gate rejections for throughput-oriented operating points.}
    \label{fig:structure}
\end{figure*}

As shown in Figure~\ref{fig:structure}, the acceptance decision has three operations. First, \method{} computes normalized target entropy $h_j$ to measure target-side uncertainty at position $j$. Entropy is not a direct acceptance criterion; entropy schedules the boundary for reliable inexact acceptance. Second, \method{} maps $h_j$ to the target-embedding neighborhood size $K_j$ and the neighborhood-mass threshold $\rho_j$. Lower entropy keeps a smaller neighborhood and a stricter mass requirement, while higher entropy enlarges the local search region and lowers the required mass. Third, \method{} constructs the scheduled neighborhood $\mathcal{N}_j$ around the target-preferred token and computes the target probability mass $M_j$ assigned to that neighborhood. The hard local-support branch accepts an inexact candidate only when it lies inside $\mathcal{N}_j$ and the scheduled mass threshold is satisfied. A separate relaxed-boundary branch can subsequently reconsider neighborhood-compatible candidates that fail this hard mass gate, using a bounded probability rule to recover throughput. The corresponding policy is
\begin{equation}
    a_j =
    \mathcal{A}_\eta(\hat{x}_j, P_j, h_j, \mathcal{N}_j, M_j),
    \label{eq:eaar_policy}
\end{equation}
where $\eta$ denotes inference-time controls for the scheduler and operating profile, including $K_{\max}$, $\rho_{\min}$, $\Delta\rho$, $\mu$, $s$, and $\lambda$. We report two named profiles, $c\in\{\mathrm{quality},\mathrm{fast}\}$, each representing a jointly configured control tuple
\begin{equation}
    \eta_c = (K_{\max}^{(c)},\rho_{\min}^{(c)},\Delta\rho^{(c)},
    \mu^{(c)},s^{(c)},\lambda^{(c)}).
    \label{eq:operating_tuple}
\end{equation}
The profile names identify the two fixed quality--throughput configurations used in evaluation.

Within a verified block, \method{} evaluates candidates from left to right. Accepted candidates are committed, and verification continues to the next position. At the first rejection, decoding commits the fallback token selected from $P_j$ by the baseline target-side decoding rule, discards the remaining drafted candidates, and starts a new block. The speculative backbone supplies candidates and target distributions, while \method{} only controls the verifier-side commitment boundary.

\subsection{Token-Wise Uncertainty}
\label{subsec:uncertainty}

\method{} first measures target-side uncertainty through normalized entropy
\begin{equation}
    h_j =
    \frac{-\sum_{v \in \mathcal{V}} P_j(v)\log P_j(v)}
    {\log |\mathcal{V}|}.
    \label{eq:entropy}
\end{equation}
Here $|\mathcal{V}|$ is the vocabulary size, and the denominator normalizes entropy to $[0,1]$. Low entropy indicates a sharp target preference, whereas higher entropy indicates ambiguity and has been linked to visual-token prediction difficulty \citep{ma2025entropy}. Entropy does not accept a candidate by itself. \method{} uses entropy as a scheduling signal that sets the admissible local region and the required target support.

Since entropy is computed after target verification, it reflects the target model's uncertainty at the same position where acceptance is decided. A fixed relaxed rule would treat sharp and ambiguous distributions in the same way. \method{} instead lets $h_j$ control how much local relaxation is allowed before the gate in Section~\ref{subsec:compatibility} tests target support.

\subsection{Entropy-Driven Scheduler}
\label{subsec:entropy_scheduling}

The entropy-driven scheduler converts target uncertainty into two acceptance-boundary controls. The first control is local search range. The neighborhood size $K_j$ determines how many tokens around the target-preferred token can be considered local substitutes. The second control is required support strength. The mass threshold $\rho_j$ determines how much target probability mass the scheduled neighborhood must contain before an inexact candidate can be trusted. Entropy only schedules these boundary values; entropy does not accept a candidate by itself. The scheduler sets the neighborhood size by
\begin{equation}
    K_j = \left\lfloor 1 + (K_{\max}-1)h_j \right\rfloor.
    \label{eq:K}
\end{equation}
Here $K_{\max}$ is the largest allowed neighborhood size. When entropy is low, $K_j$ stays close to $1$, so \method{} permits little or no local substitution around the target-preferred token. As entropy increases, $K_j$ grows and allows the verifier to consider a wider local region where multiple visual tokens may be plausible.

The scheduler sets the neighborhood-mass threshold by
\begin{equation}
    \rho_j =
    \rho_{\min} +
    \frac{\Delta \rho}
    {1 + \exp((h_j-\mu)/s)}.
    \label{eq:rho}
\end{equation}
The parameter $\rho_{\min}$ is the minimum required neighborhood mass, and $\Delta\rho$ is the extra mass requirement imposed in low-entropy regions. The parameter $\mu$ sets the entropy level where the threshold starts to relax, and $s$ controls how gradual the relaxation is. A larger $\mu$ delays relaxation until higher entropy, while a larger $s$ makes the change smoother. Thus, low-entropy positions use a stricter threshold close to $\rho_{\min}+\Delta\rho$, and high-entropy positions use a lower threshold closer to $\rho_{\min}$. The decreasing threshold makes relaxation more available under target uncertainty while still requiring the support test in Section~\ref{subsec:compatibility}.

\begin{table*}[t]
    \centering

    {\small
    \begin{tabular*}{\textwidth}{
        @{\extracolsep{\fill}}
        l
        l
        c
        c
        c
        c
        c
        @{}
    }
        \toprule
        Dataset
        & Configuration
        & Rel. Speed $\uparrow$
        & NFE $\downarrow$
        & Step Comp. $\uparrow$
        & CLIP $\uparrow$
        & FID $\downarrow$ \\
        \midrule

        \multirow{11}{*}{COCO}
        & Lumina-mGPT~\citep{liu2024lumina,so2025grouped}
        & 1.00$\times$
        & 2379.00
        & 1.00$\times$
        & 31.31
        & 30.79 \\

        & Jacobi Decoding~\citep{song2021accelerating,so2025grouped}
        & 1.01$\times$
        & 2312.00
        & 1.03$\times$
        & 31.31
        & 30.78 \\

        & SJD~\citep{teng2024accelerating,so2025grouped}
        & 2.22$\times$
        & 1058.60
        & 2.25$\times$
        & 31.31
        & 30.78 \\

        & Amplify$_{k=2}$~\citep{so2025grouped}
        & 3.40$\times$
        & 738.96
        & 3.22$\times$
        & 31.18
        & 34.79 \\

        & Addition$_{\epsilon=10^{-1}}$~\citep{so2025grouped}
        & 2.56$\times$
        & 909.12
        & 2.62$\times$
        & 31.27
        & 32.75 \\

        & LANTERN++$_{k=10,\lambda=3}$~\citep{park2025lantern++}
        & 2.41$\times$
        & 687.69
        & 3.46$\times$
        & 32.88
        & 33.67 \\

        & GSD$_{G=3}$~\citep{so2025grouped}
        & 2.54$\times$
        & 925.89
        & 2.57$\times$
        & 31.33
        & 31.50 \\

        & GSD$_{G=25}$~\citep{so2025grouped}
        & 3.77$\times$
        & 674.04
        & 3.53$\times$
        & 31.24
        & 33.55 \\

        & SJD2~\citep{teng2026speculative}
        & 3.46$\times$
        & 592.00
        & 4.02$\times$
        & 31.80
        & 31.40 \\

        & \oursquality{}
        & 3.78$\times$
        & 643.82
        & 3.70$\times$
        & \textbf{33.12}
        & 31.69 \\

        & \oursfast{}
        & \textbf{4.23$\times$}
        & \textbf{555.39}
        & \textbf{4.28$\times$}
        & 32.85
        & 35.08 \\

        \midrule

        \multirow{10}{*}{PartiPrompts}
        & Lumina-mGPT~\citep{liu2024lumina,so2025grouped}
        & 1.00$\times$
        & 2392.00
        & 1.00$\times$
        & 32.09
        & -- \\

        & Jacobi Decoding~\citep{song2021accelerating,so2025grouped}
        & 0.97$\times$
        & 2300.00
        & 1.04$\times$
        & 32.09
        & -- \\

        & SJD~\citep{teng2024accelerating,so2025grouped}
        & 2.15$\times$
        & 1035.30
        & 2.31$\times$
        & 32.09
        & -- \\

        & Amplify$_{k=2}$~\citep{so2025grouped}
        & 3.00$\times$
        & 705.13
        & 3.39$\times$
        & 31.91
        & -- \\

        & Addition$_{\epsilon=10^{-1}}$~\citep{so2025grouped}
        & 2.81$\times$
        & 755.05
        & 3.17$\times$
        & 31.92
        & -- \\

        & LANTERN++~\citep{park2025lantern++}
        & 2.30$\times$
        & 763.26
        & 3.13$\times$
        & 32.25
        & -- \\

        & GSD$_{G=3}$~\citep{so2025grouped}
        & 2.38$\times$
        & 898.97
        & 2.66$\times$
        & 32.13
        & -- \\

        & GSD$_{G=100}$~\citep{so2025grouped}
        & 4.88$\times$
        & 611.75
        & 3.91$\times$
        & 31.98
        & -- \\

        & \oursquality{}
        & 3.77$\times$
        & 640.05
        & 3.74$\times$
        & \textbf{32.54}
        & -- \\

        & \oursfast{}
        & 4.69$\times$
        & \textbf{494.73}
        & \textbf{4.83$\times$}
        & 32.02
        & -- \\

        \bottomrule
    \end{tabular*}
    }

    \caption{Comparison on COCO and PartiPrompts. Results for GSD and the
    other public baselines come from the cited papers (e.g.,
    \citealp{so2025grouped}). We ran LANTERN++, \oursquality{}, and
    \oursfast{} in the same experimental environment. Step compression
    uses $T=2379$ for COCO and $T=2392$ for PartiPrompts.
    The two EAAR profiles denote fixed quality-oriented and
    throughput-oriented configurations, respectively.
    Cross-paper speed comparisons depend on the experimental settings.}
    \label{tab:main}
\end{table*}

\subsection{Neighborhood Acceptance Gate}
\label{subsec:compatibility}

Following relaxed visual decoders that use token-space proximity to admit non-identical codes \citep{jang2024lantern,park2025lantern++}, the gate builds the local region specified by $K_j$. In \method{}, however, proximity only defines the candidate neighborhood; commitment additionally requires target-side probability support. Let
\begin{equation}
    x_j^\star = \arg\max_{v \in \mathcal{V}} P_j(v)
\end{equation}
be the target argmax token. In the frozen target-token embedding space, cosine distance is
\begin{equation}
    d(u,v) = 1 -
    \frac{\langle e_u,e_v\rangle}{\|e_u\|_2\|e_v\|_2},
\end{equation}
where $e_u$ and $e_v$ are token embeddings. The scheduled neighborhood is
\begin{equation}
    \mathcal{N}_j =
    \operatorname{TopK}_{K_j}
    \left(\{-d(v,x_j^\star)\}_{v \in \mathcal{V}}\right),
    \label{eq:neighborhood}
\end{equation}
where $\operatorname{TopK}_{K_j}$ returns the $K_j$ nearest tokens to $x_j^\star$. \method{} then computes the target probability mass assigned to the neighborhood,
\begin{equation}
    M_j = \sum_{v \in \mathcal{N}_j} P_j(v).
    \label{eq:mass}
\end{equation}
$\mathcal{N}_j$ checks local compatibility with the target preference, and $M_j$ checks target-side support. Nearest-neighbor membership alone does not commit an inexact candidate.

Exact candidates are accepted directly. The hard local-support branch accepts an inexact candidate only when it lies in the scheduled neighborhood and passes the neighborhood-mass threshold.
\begin{equation}
\begin{aligned}
a_j^{\mathrm{loc}}
&= \mathbb{I}\!\left[
    \hat{x}_j = x_j^\star
    \lor c_j
\right], \\
c_j
&=
(\hat{x}_j \in \mathcal{N}_j)
\land
(M_j \ge \rho_j).
\end{aligned}
\label{eq:local_support}
\end{equation}
Here $c_j$ is true only when the candidate lies in the scheduled neighborhood and the neighborhood has enough target probability mass. Eq.~\ref{eq:local_support} accepts an inexact candidate only when local compatibility and target-side support agree.

The boundary can be adjusted at inference time without changing model weights. The relaxed-boundary branch is intentionally less restrictive than the hard local-support branch: it only reconsiders inexact candidates that remain inside $\mathcal{N}_j$ but fail the hard mass gate in Eq.~\ref{eq:local_support}. Its bounded acceptance probability is
\begin{equation}
    p_j^{\mathrm{rel}}=\operatorname{clip}\!\left(
    \lambda\frac{P_j(\hat{x}_j)}{M_j+\epsilon},0,1\right),
    \label{eq:relaxed_boundary}
\end{equation}
where $\epsilon$ prevents division by zero and $\lambda$ controls acceptance aggressiveness. A Bernoulli trial with probability $p_j^{\mathrm{rel}}$ is performed only when $a_j^{\mathrm{loc}}=0$ and $\hat{x}_j \in \mathcal{N}_j$; otherwise decoding falls back to the target-side decision. Thus, the hard branch provides the neighborhood-and-mass reliability criterion, while the relaxed branch is a throughput-oriented relaxation that remains neighborhood-constrained. The named profile $c$ selects the jointly configured controls in Eq.~\ref{eq:operating_tuple}, shifting \method{} between quality-oriented and fast inference without retraining. The Supplementary Material provides the detailed procedure and fixed hyperparameter settings.

\begin{figure*}[t]
    \centering
    \includegraphics[width=0.48\textwidth]
        {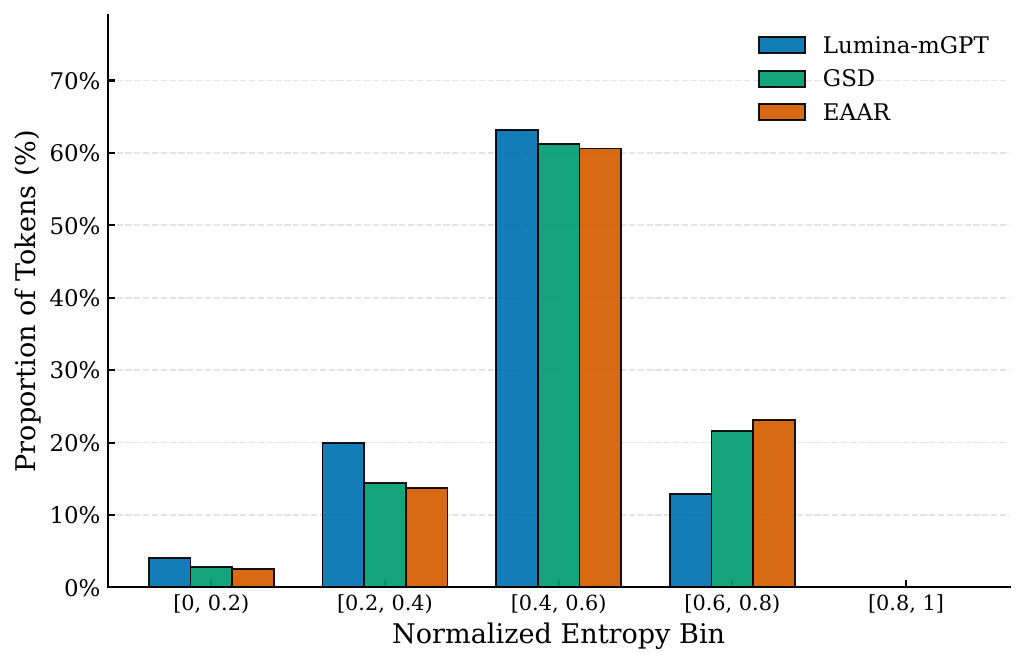}%
    \hfill
    \includegraphics[width=0.48\textwidth]
        {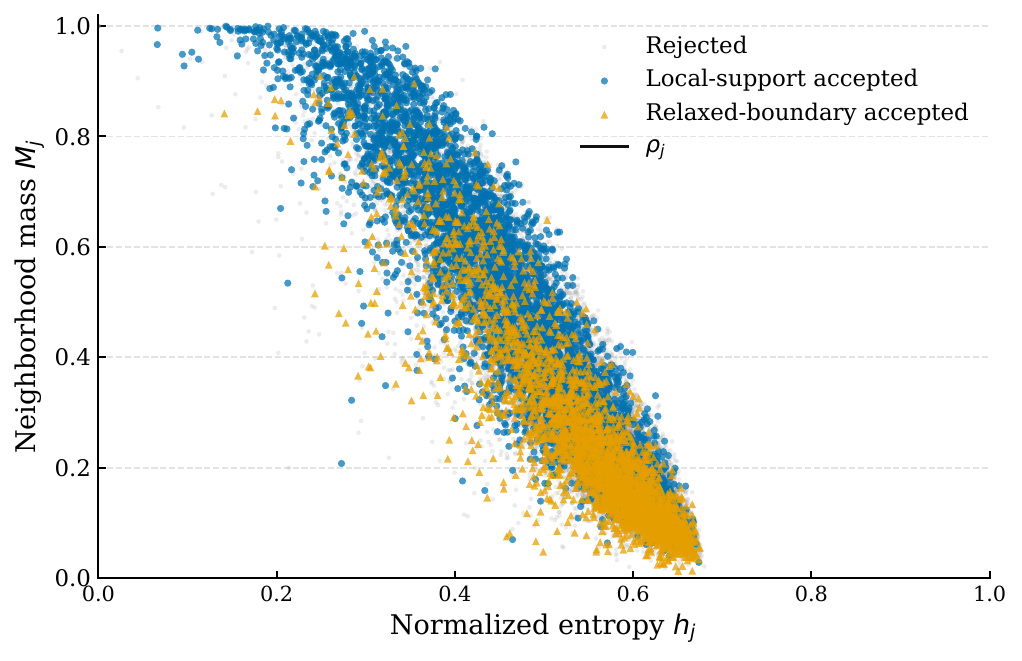}

    \caption{Reliability regimes for \method{} on COCO.
    (a) Normalized entropy distribution of verified positions.
    (b) Online entropy--mass boundary used for local-support and
    relaxed-boundary acceptance. Entropy identifies positions where
    exact identity may be conservative, while neighborhood mass
    evaluates whether the scheduled local region has sufficient
    target support.}
    \label{fig:adaptive_regime}
\end{figure*}

\section{Experiments}
\label{sec:experiments}

We evaluate \method{} along four axes: quality--speed trade-offs, component contributions, transfer to a different speculative framework, and target-side reliability diagnostics.

\subsection{Experimental Setup}
\label{subsec:setup}

\paragraph{Datasets, metrics, and protocol.}
We use COCO validation prompts \citep{lin2014microsoft} for reference-based evaluation and PartiPrompts \citep{yu2022scaling} for broader compositional and stylistic coverage. Our full-data COCO runs use 5,000 prompts. We report target-side work through \nfe{} and \stepcomp{} (Eq.~\ref{eq:stepcomp}); relative speed is measured end to end, including each method's inference-time operations, and is normalized to target-only Lumina-mGPT \citep{liu2024lumina} whenever the denominator is available. CLIP-Score measures alignment \citep{radford2021learning,hessel2021clipscore}, FID measures COCO distribution quality \citep{heusel2017gans}, and HPSv2 is an automatic preference-oriented diagnostic rather than direct human evaluation. In Table~\ref{tab:main}, results for GSD and the other public baselines come from the cited papers (e.g., \citealp{so2025grouped}). We ran LANTERN++ and both EAAR profiles using the same hardware, codebase, prompts, model backbone, and metric pipeline. Since public results can differ in hardware, sampling, and evaluation protocol, we treat their latency and absolute FID as contextual.

\paragraph{Reliability logging.}
We additionally log target entropy, neighborhood support, and acceptance decisions on COCO. CAG@4 compares short target-greedy continuations after committing an inexact draft or the target argmax; it diagnoses verifier behavior rather than perceptual image quality.

\subsection{Overall Comparison and Named Profiles}
\label{subsec:main_results}
\label{subsec:quality_speed}

Table~\ref{tab:main} compares \method{} with representative visual accelerators. On COCO, \oursquality{} reaches 3.70$\times$ \stepcomp{}, 3.78$\times$ relative speed, CLIP 33.12, FID 31.69, and HPSv2 0.2839. \oursfast{} increases relative speed to 4.23$\times$ and \stepcomp{} to 4.28$\times$ with NFE 555.39, CLIP 32.85, FID 35.08, and HPSv2 0.2802. Both profiles use the hard local-support gate. Only the fast profile enables the relaxed-boundary branch. On PartiPrompts, the corresponding profiles reach 3.74$\times$ and 4.83$\times$ \stepcomp{}, respectively. Moving from \oursquality{} to \oursfast{} on COCO gains 11.9\% relative speed, reduces NFE by 13.74\%, and increases \stepcomp{} by 15.92\%, while changing CLIP by $-0.27$, FID by $+3.39$, and HPSv2 by $-0.0037$. On COCO, LANTERN++ achieves a 2.41$\times$ end-to-end speedup over Lumina-mGPT and 3.46$\times$ \stepcomp{}. Relative to LANTERN++, \oursquality{} improves CLIP by 0.24 and lowers FID by 1.98, while \oursfast{} lowers CLIP by 0.03 and raises FID by 1.41. Without repeated seeds, the small metric differences are not presented as statistically significant.

\begin{table}[t]
    \centering

    {\small
    \setlength{\tabcolsep}{0.7mm}

    \begin{tabular*}{\columnwidth}{
        @{\extracolsep{\fill}}
        lcccccc
        @{}
    }
        \toprule

        \multirow{2}{*}{Dataset}
        & \multirow{2}{*}{Move}
        & \multirow{2}{*}{Speed}
        & NFE
        & Step
        & \multirow{2}{*}{$\Delta$CLIP}
        & \multirow{2}{*}{$\Delta$FID} \\

        & & & red. & gain & & \\

        \midrule

        COCO
        & Q/F
        & $1.12\times$
        & 13.74\%
        & 15.92\%
        & $-0.27$
        & $+3.39$ \\

        PartiPrompts
        & Q/F
        & $1.24\times$
        & 22.70\%
        & 29.37\%
        & $-0.52$
        & -- \\

        \bottomrule
    \end{tabular*}
    }

    \caption{Movement from the quality profile (Q) to the fast profile (F) within each dataset.}
    \label{tab:tradeoff}
\end{table}

Table~\ref{tab:tradeoff} summarizes this within-method movement. The named profiles jointly configure proposal and verifier controls; on PartiPrompts, the fast profile reduces \nfe{} by 22.70\% and increases \stepcomp{} by 29.37\%. Step gain is computed as $\mathrm{NFE}_{Q}/\mathrm{NFE}_{F}-1$ using directly measured target-step counts.

\subsection{Method-Aligned Ablations}
\label{subsec:ablation}

\begin{table*}[t]
    \centering

    {\small
    \setlength{\tabcolsep}{4pt}

    \begin{tabular*}{\textwidth}{
        @{\extracolsep{\fill}}
        lcccccccc
        @{}
    }
        \toprule
        & \multicolumn{1}{c}{Proposal}
        & \multicolumn{3}{c}{EAAR hard local-support gate}
        & \multicolumn{1}{c}{Optional branch}
        & \multicolumn{3}{c}{Performance} \\
        \cmidrule(lr){2-2}
        \cmidrule(lr){3-5}
        \cmidrule(lr){6-6}
        \cmidrule(lr){7-9}

        Variant
        & Supply sched.
        & Ent. sched.
        & $\hat{x}_j\!\in\!\mathcal N_j$
        & $M_j\!\ge\!\rho_j$
        & Relax.
        & SC $\uparrow$
        & NFE $\downarrow$
        & CLIP $\uparrow$ \\
        \midrule

        A0 Base decoder
        & -- & -- & -- & -- & --
        & 3.24 & 733.40 & 31.79 \\

        A1 $+$ Candidate-supply schedule
        & $\checkmark$ & -- & -- & -- & --
        & 3.38 & 704.60 & 31.80 \\

        A2 $+$ Hard local-support gate
        & $\checkmark$ & $\checkmark$ & $\checkmark$ & $\checkmark$ & --
        & 3.52 & 675.30 & \textbf{32.81} \\

        A3 $+$ Relaxed-boundary branch
        & $\checkmark$ & $\checkmark$ & $\checkmark$ & $\checkmark$ & $\checkmark$
        & 3.68 & 647.10 & 32.71 \\

        \midrule

        B1 A3 w/o entropy scheduler
        & $\checkmark$ & -- & $\checkmark$ & $\checkmark$ & $\checkmark$
        & 3.54 & 671.39 & 31.84 \\

        B2 A3 w/o neighborhood membership
        & $\checkmark$ & $\checkmark$ & -- & $\checkmark$ & $\checkmark$
        & 3.80 & 626.63 & 31.67 \\

        B3 Probability-only acceptance
        & $\checkmark$ & n/a & -- & -- & Prob.
        & \textbf{4.16} & \textbf{571.60} & 31.34 \\

        \bottomrule
    \end{tabular*}
    }

    \caption{Component-wise ablation on COCO. The proposal-side supply
    schedule is separated from \method{}'s verifier-side components.
    Entropy scheduling corresponds to Eqs.~\ref{eq:K}--\ref{eq:rho};
    neighborhood membership and mass form the hard gate in
    Eq.~\ref{eq:local_support}; Relax. denotes the optional branch in
    Eq.~\ref{eq:relaxed_boundary}. A0--A3 add components cumulatively,
    while B1--B3 remove the indicated reliability test from A3. Prob.
    denotes probability-only acceptance. SC denotes Step Compression ($T=2379$).}
    \label{tab:ablation}
\end{table*}

Table~\ref{tab:ablation} separates candidate supply from verifier-side reliability control. Proposal scheduling alone (A1) improves \stepcomp{} from 3.24$\times$ to 3.38$\times$ with nearly unchanged CLIP (31.79 vs.\ 31.80). Adding the entropy-scheduled hard local-support gate (A2) produces the largest alignment gain, reaching CLIP 32.81 while reducing NFE to 675.30 and increasing \stepcomp{} to 3.52$\times$. The optional relaxed-boundary branch (A3) raises \stepcomp{} to 3.68$\times$ and reduces NFE to 647.10 with a small CLIP decrease to 32.71. Starting from A3, removing entropy scheduling (B1) or neighborhood membership (B2) lowers CLIP to 31.84 and 31.67, respectively. Probability-only acceptance (B3) achieves the highest \stepcomp{} (4.16$\times$) but yields the lowest CLIP (31.34).

\subsection{Cross-Framework Transfer to EAGLE-2}
\label{subsec:eagle_transfer}

Our central claim concerns verifier-side acceptance rather than a particular visual tokenizer or GSD-style proposal mechanism. We use EAGLE-2 text decoding \citep{li2024eagle,li2024eagle2} as an out-of-domain transfer test: if the reliability-control principle remains useful after changing the modality, token space, target model, and speculative framework, the effect is less likely to be specific to the original visual pipeline. This experiment probes the verifier design’s portability; it doesn’t replace evaluation on a second visual backbone.

We port the policy to the released EAGLE-2 setup with a Vicuna-7B target and evaluate six tasks spanning dialogue, code generation, mathematics, instruction following, summarization, and question answering. Efficiency is measured by pooled tokens per target-verification cycle, $\tau$; checkpoint identifiers, decoding parameters, sample counts, and judging details are provided in the Supplementary Material.

\begin{table}[t]
    \centering
    \footnotesize
    \setlength{\tabcolsep}{2.5pt}
    \begin{tabular*}{\columnwidth}{@{\extracolsep{\fill}}lccc@{}}
        \toprule
        Benchmark & $\tau$: B/E & Gain & Judge: B/E \\
        \midrule
        MT-Bench & 5.02/5.16 & $+2.95\%$ & 4.42/4.55 \\
        HumanEval & 5.58/5.68 & $+1.85\%$ & 2.55/2.81 \\
        GSM8K & 5.09/5.15 & $+1.06\%$ & 2.98/3.06 \\
        Alpaca & 4.78/4.93 & $+3.10\%$ & 5.98/6.09 \\
        CNN/DM & 4.05/4.15 & $+2.48\%$ & 7.71/7.82 \\
        NQ & 3.80/3.83 & $+0.80\%$ & 5.26/5.36 \\
        \midrule
        Macro avg. & -- & $+2.04\%$ & 4.82/4.95 \\
        \bottomrule
    \end{tabular*}
    \caption{EAGLE-2 transfer. B/E denotes Base/\method{}; the automatic judge is a supporting quality diagnostic.}
    \label{tab:eagle_transfer}
\end{table}

\method{} improves $\tau$ on all six tasks by 0.80--3.10\% (2.04\% macro average), with no recorded task-level judge decrease. The consistent gains support portability of the verifier-side principle across speculative frameworks. Because the exact external judge-backend revision was not retained, judge scores are treated as supporting observations rather than definitive quality evidence.

\subsection{Reliability Analysis and Adaptive Regime}
\label{subsec:reliability}
Figure~\ref{fig:adaptive_regime} illustrates the entropy regime targeted by \method{} \citep{ma2025entropy}: exact identity can be conservative outside low-entropy positions, but entropy alone cannot justify relaxation. The candidate must also lie in the scheduled embedding neighborhood, and that neighborhood must carry sufficient target mass; otherwise the verifier has no positive local-support evidence.

For accepted inexact candidates, CAG@4 is the fraction of matching target-greedy tokens over the next four positions after committing either the draft or the target argmax. We compute it on 200 COCO prompts (935{,}011 verified positions) using 300 sampled accepted inexact events per group. It measures short-horizon trajectory preservation, not perceptual equivalence, human preference, or formal probability preservation; image-level metrics remain the primary quality evidence.

\begin{figure}[t]
    \centering
    \includegraphics[width=\linewidth]{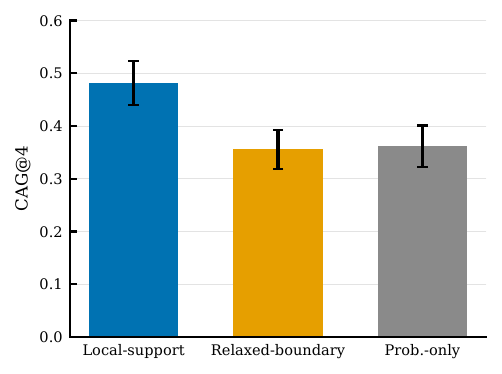}
    \caption{CAG@4 on COCO. Local-support, relaxed-boundary, and prob.-only denote the corresponding acceptance categories; higher values indicate stronger short-horizon target-continuation agreement.}
    \label{fig:reliability}
\end{figure}

Local-support events achieve CAG@4 $0.4817\pm0.0416$, above relaxed-boundary ($0.3558\pm0.0374$) and probability-only events ($0.3617\pm0.0393$). The scores in Figure~\ref{fig:reliability} correspond to an average of 1.93 matching tokens per four-token continuation for local-support events and 1.42 for relaxed-boundary events. Both groups satisfy the neighborhood membership test, but only local-support events meet the mass threshold. This gap suggests that neighborhood mass helps identify which nearby tokens are more likely to preserve the target continuation. Together with Table~\ref{tab:ablation}, this confirms that neighborhood-and-mass support is the reliability anchor, while the relaxed branch mainly recovers throughput under a neighborhood constraint. Accordingly, the fast profile is reported with FID, CLIP, HPSv2, and speed together rather than by acceptance rate alone.

\section{Conclusion}
\label{sec:conclusion}

We introduced \method{}, a training-free verifier-side policy for visual autoregressive speculative decoding. \method{} uses target entropy to schedule a hard local-support gate: entropy sets the target-embedding neighborhood and required probability mass, and the gate commits an inexact candidate only when both conditions hold. An optional neighborhood-constrained branch reconsiders hard-gate rejections for faster inference. Across COCO and PartiPrompts, the quality and fast profiles expose a controllable quality--throughput frontier without retraining. In the COCO ablation, optional relaxation raises step compression from 3.52$\times$ to 3.68$\times$ while retaining a higher CLIP score than probability-only acceptance (32.71 vs.\ 31.34). This reinforces our central claim: approximate visual speculative decoding should be judged by whether verification separates reliable local substitutions from unsupported relaxations, not only by candidate supply.




\section*{Acknowledgments}
This work was supported by the Shandong Provincial Key R\&D Program
(Major Technological Innovation Project) ``Research and Application of
Multi-Agent Collaborative Technologies for Public Safety''
(Project No.~2026CXGC010110), the China National Natural Science
Foundation (No.~62441228), and the Science and Technology Tackling
Program of Anhui Province (No.~202423k09020016).

\bibliography{aaai2027}

@inproceedings{stern2018blockwise,
  title     = {Blockwise Parallel Decoding for Deep Autoregressive Models},
  author    = {Stern, Mitchell and Shazeer, Noam and Uszkoreit, Jakob},
  booktitle = {Advances in Neural Information Processing Systems},
  year      = {2018}
}

@article{chen2023accelerating,
  title   = {Accelerating Large Language Model Decoding with Speculative Sampling},
  author  = {Chen, Charlie and Borgeaud, Sebastian and Irving, Geoffrey and Lespiau, Jean-Baptiste and Sifre, Laurent and Jumper, John},
  journal = {arXiv preprint arXiv:2302.01318},
  year    = {2023}
}

@inproceedings{leviathan2023fast,
  title     = {Fast Inference from Transformers via Speculative Decoding},
  author    = {Leviathan, Yaniv and Kalman, Matan and Matias, Yossi},
  booktitle = {International Conference on Machine Learning},
  pages     = {19274--19286},
  year      = {2023},
  publisher = {PMLR}
}

@inproceedings{miao2023specinfer,
  title     = {{SpecInfer}: Accelerating Generative Large Language Model Serving with Tree-based Speculative Inference and Verification},
  author    = {Miao, Xupeng and Oliaro, Gabriele and Zhang, Zhihao and Cheng, Xinhao and Wang, Zeyu and Zhang, Zhengxin and Wong, Rae Ying Yee and Zhu, Alan and Yang, Lijie and Shi, Xiaoxiang and Shi, Chunan and Chen, Zhuoming and Arfeen, Daiyaan and Abhyankar, Reyna and Jia, Zhihao},
  booktitle = {International Conference on Architectural Support for Programming Languages and Operating Systems},
  year      = {2024}
}

@inproceedings{sun2023spectr,
  title     = {{SpecTr}: Fast Speculative Decoding via Optimal Transport},
  author    = {Sun, Ziteng and Suresh, Ananda Theertha and Ro, Jae Hun and Beirami, Ahmad and Jain, Himanshu and Yu, Felix},
  booktitle = {Advances in Neural Information Processing Systems},
  year      = {2023}
}

@inproceedings{zhou2023distillspec,
  title     = {{DistillSpec}: Improving Speculative Decoding via Knowledge Distillation},
  author    = {Zhou, Yongchao and Lyu, Kaifeng and Rawat, Ankit Singh and Menon, Aditya Krishna and Rostamizadeh, Afshin and Kumar, Sanjiv and Kagy, Jean-Fran{\c{c}}ois and Agarwal, Rishabh},
  booktitle = {International Conference on Learning Representations},
  year      = {2024}
}

@inproceedings{cai2024medusa,
  title     = {{Medusa}: Simple LLM Inference Acceleration Framework with Multiple Decoding Heads},
  author    = {Cai, Tianle and Li, Yuhong and Geng, Zhengyang and Peng, Hongwu and Lee, Jason D. and Chen, Deming and Dao, Tri},
  booktitle = {International Conference on Machine Learning},
  year      = {2024}
}

@inproceedings{li2024eagle,
  title     = {{EAGLE}: Speculative Sampling Requires Rethinking Feature Uncertainty},
  author    = {Li, Yuhui and Wei, Fangyun and Zhang, Chao and Zhang, Hongyang},
  booktitle = {International Conference on Machine Learning},
  year      = {2024}
}

@inproceedings{li2024eagle2,
  title     = {{EAGLE-2}: Faster Inference of Language Models with Dynamic Draft Trees},
  author    = {Li, Yuhui and Wei, Fangyun and Zhang, Chao and Zhang, Hongyang},
  booktitle = {Proceedings of the 2024 Conference on Empirical Methods in Natural Language Processing},
  year      = {2024}
}

@inproceedings{fu2024lookahead,
  title     = {Break the Sequential Dependency of LLM Inference Using Lookahead Decoding},
  author    = {Fu, Yichao and Bailis, Peter and Stoica, Ion and Zhang, Hao},
  booktitle = {International Conference on Machine Learning},
  year      = {2024}
}

@inproceedings{hu2024accelerated,
  title     = {Accelerated Speculative Sampling Based on Tree Monte Carlo},
  author    = {Hu, Zhengmian and Huang, Heng},
  booktitle = {International Conference on Machine Learning},
  year      = {2024}
}

@inproceedings{yin2024theoretical,
  title     = {A Theoretical Perspective for Speculative Decoding Algorithm},
  author    = {Yin, Ming and Chen, Minshuo and Huang, Kaixuan and Wang, Mengdi},
  booktitle = {Advances in Neural Information Processing Systems},
  year      = {2024}
}

@article{zhong2025speeding,
  title={Speeding up Speculative Decoding via Sequential Approximate Verification},
  author={Zhong, Meiyu and Teku, Noel and Tandon, Ravi},
  journal={arXiv preprint arXiv:2502.04557},
  year={2025}
}

@inproceedings{oord2017vqvae,
  title     = {Neural Discrete Representation Learning},
  author    = {van den Oord, Aaron and Vinyals, Oriol and Kavukcuoglu, Koray},
  booktitle = {Advances in Neural Information Processing Systems},
  year      = {2017}
}

@inproceedings{razavi2019generating,
  title     = {Generating Diverse High-Fidelity Images with {VQ-VAE-2}},
  author    = {Razavi, Ali and van den Oord, Aaron and Vinyals, Oriol},
  booktitle = {Advances in Neural Information Processing Systems},
  year      = {2019}
}

@inproceedings{esser2021taming,
  title     = {Taming Transformers for High-Resolution Image Synthesis},
  author    = {Esser, Patrick and Rombach, Robin and Ommer, Bj{\"o}rn},
  booktitle = {Proceedings of the IEEE/CVF Conference on Computer Vision and Pattern Recognition},
  pages     = {12873--12883},
  year      = {2021}
}

@inproceedings{yu2021vector,
  title     = {Vector-Quantized Image Modeling with Improved {VQGAN}},
  author    = {Yu, Jiahui and Li, Xin and Koh, Jing Yu and Zhang, Han and Pang, Ruoming and Qin, James and Ku, Alexander and Xu, Yuanzhong and Baldridge, Jason and Wu, Yonghui},
  booktitle = {International Conference on Learning Representations},
  year      = {2022}
}

@article{zhu2024scalingcodebook,
  title   = {Scaling the Codebook Size of {VQGAN} to 100,000 with a Utilization Rate of 99\%},
  author  = {Zhu, Lei and Wei, Fangyun and Lu, Yanye and Chen, Dong},
  journal = {arXiv preprint arXiv:2406.11837},
  year    = {2024}
}

@inproceedings{ramesh2021zero,
  title     = {Zero-Shot Text-to-Image Generation},
  author    = {Ramesh, Aditya and Pavlov, Mikhail and Goh, Gabriel and Gray, Scott and Voss, Chelsea and Radford, Alec and Chen, Mark and Sutskever, Ilya},
  booktitle = {International Conference on Machine Learning},
  pages     = {8821--8831},
  year      = {2021},
  publisher = {PMLR}
}

@article{yu2022scaling,
  title={Scaling Autoregressive Models for Content-Rich Text-to-Image Generation},
  author={Yu, Jiahui and Xu, Yuanzhong and Koh, Jing Yu and Luong, Thang and Baid, Gunjan and Wang, Zirui and Vasudevan, Vijay and Ku, Alexander and Yang, Yinfei and Ayan, Burcu Karagol and Hutchinson, Ben and Han, Wei and Parekh, Zarana and Li, Xin and Zhang, Han and Baldridge, Jason and Wu, Yonghui},
  journal={Transactions on Machine Learning Research},
  year={2022}
}

@article{sun2024llamagen,
  title   = {Autoregressive Model Beats Diffusion: Llama for Scalable Image Generation},
  author  = {Sun, Peize and Jiang, Yi and Chen, Shoufa and Zhang, Shilong and Peng, Bingyue and Luo, Ping and Yuan, Zehuan},
  journal = {arXiv preprint arXiv:2406.06525},
  year    = {2024}
}

@article{liu2024lumina,
  title={Lumina-mgpt: Illuminate flexible photorealistic text-to-image generation with multimodal generative pretraining},
  author={Liu, Dongyang and Zhao, Shitian and Zhuo, Le and Lin, Weifeng and Xin, Yi and Li, Xinyue and Qin, Qi and Qiao, Yu and Li, Hongsheng and Gao, Peng},
  journal={arXiv preprint arXiv:2408.02657},
  year={2024}
}

@article{team2024chameleon,
  title   = {Chameleon: Mixed-Modal Early-Fusion Foundation Models},
  author  = {{Chameleon Team}},
  journal = {arXiv preprint arXiv:2405.09818},
  year    = {2024}
}

@inproceedings{tian2024var,
  title     = {Visual Autoregressive Modeling: Scalable Image Generation via Next-Scale Prediction},
  author    = {Tian, Keyu and Jiang, Yi and Yuan, Zehuan and Peng, Bingyue and Wang, Liwei},
  booktitle = {Advances in Neural Information Processing Systems},
  year      = {2024}
}

@article{xin2025lumina2,
  title   = {{Lumina-mGPT} 2.0: Stand-Alone AutoRegressive Image Modeling},
  author  = {Xin, Yi and Yan, Juncheng and Qin, Qi and Li, Zhen and Liu, Dongyang and Li, Shicheng and Huang, Victor Shea-Jay and Zhou, Yupeng and Zhang, Renrui and Zhuo, Le and Han, Tiancheng and Sun, Xiaoqing and Luo, Siqi and Wang, Mengmeng and Fu, Bin and Cao, Yuewen and Li, Hongsheng and Zhai, Guangtao and Liu, Xiaohong and Qiao, Yu and Gao, Peng},
  journal = {arXiv preprint arXiv:2507.17801},
  year    = {2025}
}

@inproceedings{xiong2025gigatok,
  title     = {{GigaTok}: Scaling Visual Tokenizers to 3 Billion Parameters for Autoregressive Image Generation},
  author    = {Xiong, Tianwei and Liew, Jun Hao and Huang, Zilong and Feng, Jiashi and Liu, Xihui},
  booktitle = {Proceedings of the IEEE/CVF International Conference on Computer Vision},
  year      = {2025}
}

@article{chu2026semantic,
  title   = {End-to-End Autoregressive Image Generation with 1D Semantic Tokenizer},
  author  = {Chu, Wenda and Zhang, Bingliang and Han, Jiaqi and Li, Yizhuo and Yang, Linjie and Yue, Yisong and Guo, Qiushan},
  journal = {arXiv preprint arXiv:2605.00503},
  year    = {2026},
  note    = {ICML 2026 Spotlight}
}

@inproceedings{song2021accelerating,
  title     = {Accelerating Feedforward Computation via Parallel Nonlinear Equation Solving},
  author    = {Song, Yang and Meng, Chenlin and Liao, Renjie and Ermon, Stefano},
  booktitle = {International Conference on Machine Learning},
  pages     = {9791--9800},
  year      = {2021},
  publisher = {PMLR}
}

@inproceedings{teng2024accelerating,
  title     = {Accelerating Auto-Regressive Text-to-Image Generation with Training-Free Speculative Jacobi Decoding},
  author    = {Teng, Yao and Shi, Han and Liu, Xian and Ning, Xuefei and Dai, Guohao and Wang, Yu and Li, Zhenguo and Liu, Xihui},
  booktitle = {International Conference on Learning Representations},
  year      = {2025}
}

@inproceedings{he2024zipar,
  title={{ZipAR}: Parallel Autoregressive Image Generation through Spatial Locality},
  author={He, Yefei and Chen, Feng and He, Yuanyu and He, Shaoxuan and Zhou, Hong and Zhang, Kaipeng and Zhuang, Bohan},
  booktitle={Proceedings of the 42nd International Conference on Machine Learning},
  pages={22368--22378},
  year={2025},
  volume={267},
  series={Proceedings of Machine Learning Research},
  publisher={PMLR}
}

@inproceedings{wang2024parallelized,
  title     = {Parallelized Autoregressive Visual Generation},
  author    = {Wang, Yuqing and Ren, Shuhuai and Lin, Zhijie and Han, Yujin and Guo, Haoyuan and Yang, Zhenheng and Zou, Difan and Feng, Jiashi and Liu, Xihui},
  booktitle = {Proceedings of the IEEE/CVF Conference on Computer Vision and Pattern Recognition},
  year      = {2025}
}

@inproceedings{so2025grouped,
  title     = {Grouped Speculative Decoding for Autoregressive Image Generation},
  author    = {So, Junhyuk and Shin, Juncheol and Kook, Hyunho and Park, Eunhyeok},
  booktitle = {Proceedings of the IEEE/CVF International Conference on Computer Vision},
  year      = {2025}
}

@inproceedings{jang2024lantern,
  title     = {{LANTERN}: Accelerating Visual Autoregressive Models with Relaxed Speculative Decoding},
  author    = {Jang, Doohyuk and Park, Sihwan and Yang, June Yong and Jung, Yeonsung and Yun, Jihun and Kundu, Souvik and Kim, Sung-Yub and Yang, Eunho},
  booktitle = {International Conference on Learning Representations},
  year      = {2025}
}

@article{park2025lantern++,
  title={Lantern++: Enhancing relaxed speculative decoding with static tree drafting for visual auto-regressive models},
  author={Park, Sihwan and Jang, Doohyuk and Kim, Sungyub and Kundu, Souvik and Yang, Eunho},
  journal={arXiv preprint arXiv:2502.06352},
  year={2025}
}

@inproceedings{teng2026speculative,
  title     = {Speculative Jacobi-Denoising Decoding for Accelerating Autoregressive Text-to-image Generation},
  author    = {Teng, Yao and Wang, Fu-Yun and Liu, Xian and Chen, Zhekai and Shi, Han and Wang, Yu and Li, Zhenguo and Liu, Weiyang and Zou, Difan and Liu, Xihui},
  booktitle = {The Thirty-ninth Annual Conference on Neural Information Processing Systems},
  year      = {2026},
  url       = {https://openreview.net/forum?id=y2eWc6jrlu}
}

@article{teng2025sjdpp,
  title   = {{SJD++}: Improved Speculative Jacobi Decoding for Training-free Acceleration of Discrete Auto-regressive Text-to-Image Generation},
  author  = {Teng, Yao and Jiang, Zhihuan and Shi, Han and Liu, Xian and Ning, Xuefei and Dai, Guohao and Wang, Yu and Li, Zhenguo and Liu, Xihui},
  journal = {arXiv preprint arXiv:2512.07503},
  year    = {2025}
}

@article{wang2024continuous,
  title   = {Continuous Speculative Decoding for Autoregressive Image Generation},
  author  = {Wang, Zili and Zhang, Robert and Ding, Kun and Yang, Qi and Li, Fei and Xiang, Shiming},
  journal = {arXiv preprint arXiv:2411.11925},
  year    = {2024}
}

@article{hu2025dream,
  title   = {{DREAM}: Drafting with Refined Target Features and Entropy-Adaptive Cross-Attention Fusion for Multimodal Speculative Decoding},
  author  = {Hu, Yunhai and Xia, Tianhua and Liu, Zining and Raman, Rahul and Liu, Xingyu and Bao, Bo and Sather, Eric and Thangarasa, Vithursan and Zhang, Sai Qian},
  journal = {arXiv preprint arXiv:2505.19201},
  year    = {2025}
}

@inproceedings{kang2025vispec,
  title     = {{ViSpec}: Accelerating Vision-Language Models with Vision-Aware Speculative Decoding},
  author    = {Kang, Jialiang and Shu, Han and Li, Wenshuo and Zhai, Yingjie and Chen, Xinghao},
  booktitle = {Advances in Neural Information Processing Systems},
  year      = {2025}
}

@article{ma2025entropy,
  title   = {Towards Better \& Faster Autoregressive Image Generation: From the Perspective of Entropy},
  author  = {Ma, Xiaoxiao and Zhao, Feng and Ling, Pengyang and Qiu, Haibo and Wei, Zhixiang and Yu, Hu and Huang, Jie and Zeng, Zhixiong and Ma, Lin},
  journal = {arXiv preprint arXiv:2510.09012},
  year    = {2025}
}

@inproceedings{holtzman2020curious,
  title     = {The Curious Case of Neural Text Degeneration},
  author    = {Holtzman, Ari and Buys, Jan and Du, Li and Forbes, Maxwell and Choi, Yejin},
  booktitle = {International Conference on Learning Representations},
  year      = {2020}
}

@article{meister2023locally,
  title   = {Locally Typical Sampling},
  author  = {Meister, Clara and Pimentel, Tiago and Wiher, Gian and Cotterell, Ryan},
  journal = {Transactions of the Association for Computational Linguistics},
  volume  = {11},
  pages   = {102--121},
  year    = {2023}
}

@inproceedings{lin2014microsoft,
  title     = {Microsoft {COCO}: Common Objects in Context},
  author    = {Lin, Tsung-Yi and Maire, Michael and Belongie, Serge and Hays, James and Perona, Pietro and Ramanan, Deva and Doll{\'a}r, Piotr and Zitnick, C. Lawrence},
  booktitle = {European Conference on Computer Vision},
  pages     = {740--755},
  year      = {2014},
  publisher = {Springer}
}

@inproceedings{radford2021learning,
  title     = {Learning Transferable Visual Models From Natural Language Supervision},
  author    = {Radford, Alec and Kim, Jong Wook and Hallacy, Chris and Ramesh, Aditya and Goh, Gabriel and Agarwal, Sandhini and Sastry, Girish and Askell, Amanda and Mishkin, Pamela and Clark, Jack and Krueger, Gretchen and Sutskever, Ilya},
  booktitle = {International Conference on Machine Learning},
  pages     = {8748--8763},
  year      = {2021},
  publisher = {PMLR}
}

@inproceedings{hessel2021clipscore,
  title     = {{CLIPScore}: A Reference-Free Evaluation Metric for Image Captioning},
  author    = {Hessel, Jack and Holtzman, Ari and Forbes, Maxwell and Le Bras, Ronan and Choi, Yejin},
  booktitle = {Proceedings of the 2021 Conference on Empirical Methods in Natural Language Processing},
  pages     = {7514--7528},
  year      = {2021}
}

@inproceedings{heusel2017gans,
  title     = {{GANs} Trained by a Two Time-Scale Update Rule Converge to a Local Nash Equilibrium},
  author    = {Heusel, Martin and Ramsauer, Hubert and Unterthiner, Thomas and Nessler, Bernhard and Hochreiter, Sepp},
  booktitle = {Advances in Neural Information Processing Systems},
  year      = {2017}
}

@inproceedings{yu2023language,
  title     = {Language Model Beats Diffusion -- Tokenizer is Key to Visual Generation},
  author    = {Yu, Lijun and Lezama, Jos{\'e} and Gundavarapu, Nitesh B. and Versari, Luca and Sohn, Kihyuk and Minnen, David and Cheng, Yong and Birodkar, Vighnesh and Gupta, Agrim and Gu, Xiuye and Hauptmann, Alexander G. and Gong, Boqing and Yang, Ming-Hsuan and Essa, Irfan and Ross, David A. and Jiang, Lu},
  booktitle = {International Conference on Learning Representations},
  year      = {2024}
}

\end{document}